\documentclass{midl} 

\usepackage{mwe} 
\usepackage{booktabs}
\usepackage{colortbl} 
\usepackage{placeins} 

\makeatletter
\renewcommand{\ps@jmlrtps}{%
  \let\@mkboth\@gobbletwo
  \def\@oddhead{\hfill\small Preprint\hfill}
  \def\@oddfoot{\hfill\small\thepage\hfill}
  \let\@evenhead\@oddhead
  \let\@evenfoot\@oddfoot
}
\makeatother

\title[Linear Embedding Space Counterfactuals]{Chest X-Ray Counterfactual Generation via Linear Editing and Inversion of Foundation Model Embeddings}

\midlauthor{\Name{Felix N{\"u}tzel\nametag{$^{1}$}} \orcid{0009-0000-8277-172X} \Email{felix.nuetzel@fau.de}\\
\Name{{\"O}mer Durug{\"o}l\nametag{$^{1}$}} \orcid{0009-0005-4489-0556} \Email{oemer.durugoel@fau.de}\\
\Name{Mischa Dombrowski\nametag{$^{1}$}} \orcid{0000-0003-1061-8990} \Email{mischa.dombrowski@fau.de}\\
\Name{Luca Hagen\nametag{$^{1}$}} \orcid{0009-0005-0990-6807} 
\Email{luca.hagen@fau.de}\\
\Name{Teodora Spasojevic\nametag{$^{1}$}} \orcid{0009-0007-4587-8051} \Email{teodora.spasojevic@fau.de} \\
\Name{Bernhard Kainz\nametag{$^{1,2}$}}\orcid{0000-0002-7813-5023}\Email{bernhard.kainz@fau.de}\\
\addr $^{1}$ Friedrich-Alexander-Universit{\"a}t Erlangen-N{\"u}rnberg \\
\addr $^{2}$ Imperial College London
}

\makeatletter\renewcommand*\@jmlrenddoc{\FloatBarrier\global\let\@reprint\@empty}\makeatother
\begin{document}
\maketitle
\begin{abstract}
In medical imaging, counterfactual image generation is a useful tool for bias assessment, data augmentation, and classifier explainability. However, counterfactuals are mainly realised either by deep structural causal models, which require individually designed and trained mechanisms, or by diffusion models, which are expensive to train and often lack controllability. We demonstrate a simple alternative by fitting a joint ridge regression from findings and covariates to the embeddings of a pretrained foundation model (MedSigLIP). Its coefficients can be used to obtain the closed-form direction in which each finding moves the embedding, while all other findings and covariates are held fixed. To transfer these edits to image space, we introduce embedding pre-image decoding, which optimises the input tokens of a frozen embedding decoder trained for reconstruction until the re-encoded image reflects the desired embedding change. The resulting change is added to the original image, without needing to train a generator on labels or counterfactuals. When adding and removing findings on MIMIC-CXR, our method reaches the highest edit strengths on an independent classifier while leaking substantially less confounder information than diffusion-based editors such as RadEdit. These advantages transfer zero-shot to CheXpert. Code and model weights are available at \url{https://github.com/Felix-012/EPDCounterfactuals}.
\end{abstract}

\section{Introduction}
\begin{figure}[t]
\centering
\includegraphics[width=\textwidth]{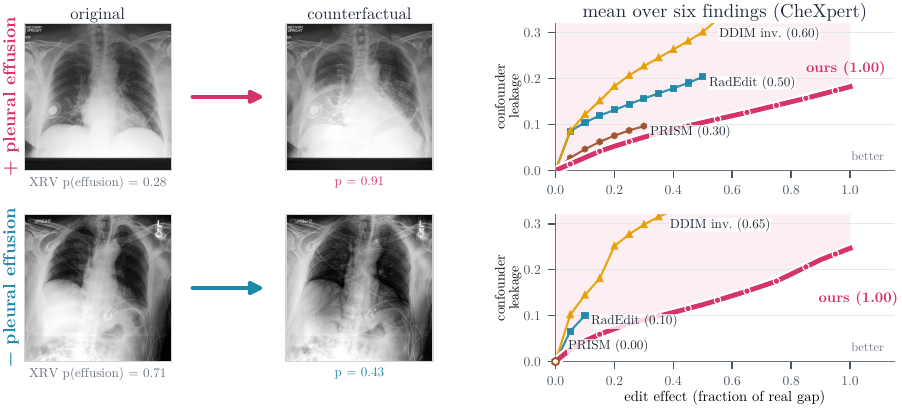}
\caption{Counterfactuals from linear edits of foundation-model embeddings. Left: adding and removing pleural effusion on typical held-out CheXpert images. Right: confounder leakage vs.\ edit effect on CheXpert, averaged over six findings (shaded: the region our curve dominates; in brackets: reach).}\label{fig:teaser}
\end{figure}

Counterfactual image generation shows what an image would look like if one of its attributes were different. In medical imaging, this could be the presence of a specific disease, or different values of confounders like the acquisition or the patient's age. Counterfactuals can be used to identify shortcut learning in classifiers~\citep{degrave2025auditing}, to explain classifier decisions~\citep{singla2023explaining}, or to augment training data~\citep{bender2023cfkd}. To be useful, an edit should only change the chosen target attribute, while keeping the rest of the image as faithful to the original as possible. In practice, this is difficult, since most attributes are correlated with others.

Existing approaches such as deep structural causal models~\citep{pawlowski2020dscm,ribeiro2023high_fidelity} model the dependencies between attributes explicitly, but require mechanisms, image generators, and attribute predictors to be designed and trained for every set of variables. Meanwhile, text-conditioned diffusion models~\citep{perez2025radedit,kumar2025prism} instead edit the image via prompt changes, which is costly in terms of training and often inference, while offering no way to keep covariates such as acquisition or demographics fixed.

Importantly, medical foundation models such as MedSigLIP~\citep{sellergren2026medgemma} often already encode findings, acquisition, and demographics in their embeddings. We make use of this by fitting a joint ridge regression from 13 findings and five covariates to the embedding, whose coefficient for a finding gives an edit direction with all other concepts held fixed, similar to the linear model of~\citet{peng2025latent}. To translate the edit to image space, we train a label-agnostic decoder for reconstruction and introduce embedding pre-image decoding (EPD), which optimises the input tokens of the decoder until the decoded image re-encodes to the edited embedding. The resulting change is then added to the original image, retaining its resolution and identity.
We evaluate adding and removing findings on MIMIC-CXR~\citep{johnson2019mimic-cxr} and via zero-shot transfer on CheXpert~\citep{irvin2019chexpert}, computing metrics based on a classifier and an unrelated foundation model. In summary, these are our contributions:
\begin{itemize}
    \item We generate high-resolution chest X-ray counterfactuals with a linear concept model in the embedding space of a vision-language foundation model (MedSigLIP), so that each edit changes one finding while other findings and covariates stay fixed.
    \item We introduce embedding pre-image decoding (EPD), which translates embedding edits to image space by optimising the input tokens of a frozen decoder.
    \item Against diffusion-based and latent-space editors on MIMIC-CXR and CheXpert, our edits reach the largest effect on an independent classifier while leaking less confounder information.
    \item We show that our regression directions leak less than the directions obtained via common alternatives, including Procrustes alignment~\citep{bender2026DiDAE} or projection~\citep{shen2020interpreting}.
\end{itemize}

\section{Related Work}
\paragraph{Causal Counterfactual Image Generation}
A principled approach to counterfactuals in medical imaging is provided by (Deep) Structural Causal Models (DSCMs)~\cite{pawlowski2020dscm,ribeiro2023high_fidelity}, in which each variable has a learned mechanism given its parents in a specified graph. This makes the three steps of a counterfactual explicit: abduction (inferring the exogenous noise), intervention (fixing an attribute), and prediction (re-evaluating the mechanisms downstream). However, it also requires training several (invertible) models, which is often unstable. \citet{peng2025latent} simplified the image mechanism to a linear model in a VQ-VAE~\cite{oord2017vqvae} latent space, where abduction is the regression residual, while \citet{xing2026generating} specialise pretrained generative foundation models as the image mechanism. We use a similar linear model, but fit it in a frozen foundation-model embedding, in order to leverage the concept encoding present in the pooled embedding space.

\paragraph{Editing Directions in Foundation Model Embeddings}
Concept-based interpretability represents a concept as a direction in a representation space, e.g.\ the normal of a classifier (CAVs~\cite{kim2018tcav}) or a regression from the concept to the activations (Pattern-CAVs~\cite{pahde2025navigating}). In generative models, \citet{shen2020interpreting} showed that attributes are often encoded as approximately linear directions in latent space. For chest X-rays, Latent Shift~\cite{cohen2021latent_shift} generates counterfactuals through classifier gradients in autoencoder latent space, \citet{maksudov2026towards} replaced these gradients with clinically defined concept vectors, while SAE-RAD~\cite{abdulaal2024xrayworth15features} edits sparse autoencoder features of radiological foundation models. Closest to us, DiDAE~\cite{bender2026DiDAE} edits frozen foundation-model embeddings along directions from supervised orthogonal Procrustes alignment or unsupervised decompositions, and decodes them with a trained conditional diffusion decoder. In contrast, our directions come from a joint regression on all findings and covariates, i.e.\ they are the effect of one finding with everything else held fixed, with only the decoded change being added to the original image.

Optimising the input of a generative model so that its output corresponds to a target in feature space has been used for several objectives, such as the features of a network~\citep{nguyen2016synthesizing}, edits in GAN latent space~\citep{zhu2016generative}, or semantic CLIP loss~\citep{patashnik2021styleclip}. In contrast, EPD does not use the edit as the direct objective, but defines the change beforehand on the pooled embeddings. Then, EPD optimises the corresponding patch tokens relatively to the pooled change, so that images re-encode to a similar edit in our representation space.

\paragraph{Medical Image Editing}
Chest X-ray counterfactuals are typically generated with text-conditioned diffusion models fine-tuned on radiographs~\cite{bluethgen2024roentgen}, often using DDIM inversion~\cite{song2021ddim} within the framework of~\citet{sanchez2022diffusion}. Examples include BiomedJourney~\cite{gu2023biomedjourney}, which learns instruction-based edits from disease progression, RadEdit~\cite{perez2025radedit}, which restricts edits with masks, and PRISM~\cite{kumar2025prism}, which edits with prompt-to-prompt attention control~\citep{hertz2023prompt} after null-text inversion~\citep{mokady2023null}, as well as generic editors such as SDEdit~\cite{meng2022sdedit}. Earlier work used GANs~\cite{matan2022chexplain, singla2023explaining}, and such counterfactuals have been used to check classifiers for shortcuts~\cite{degrave2025auditing, cooke2026roentmod}. These approaches control the change only through the prompt and, at best, a spatial mask, whereas our edits hold acquisition and demographic covariates fixed by construction.

\section{Method}\label{sec:method}
\begin{figure}[t]
\centering
\includegraphics[width=\textwidth]{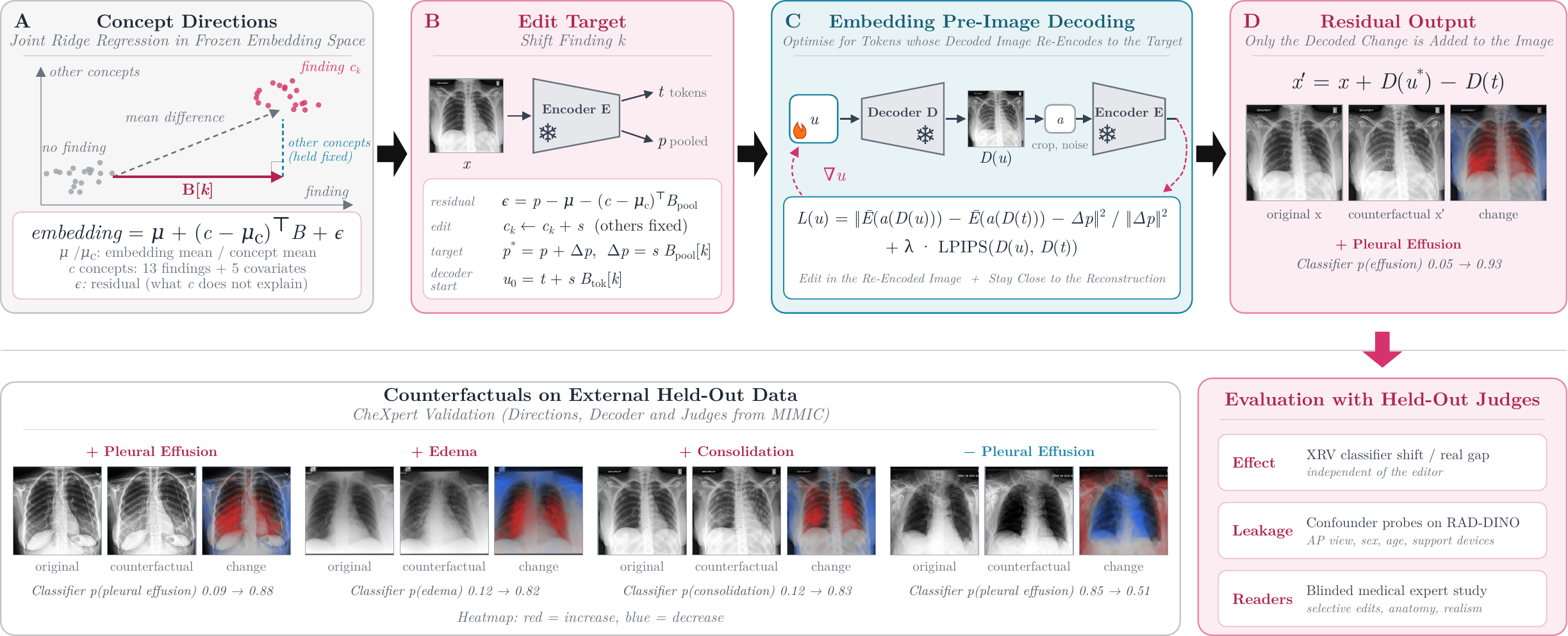}
\caption{Method overview. (A) The joint ridge regression from findings and acquisition / demographic covariates to the frozen embedding gives a
direction $B[k]$ for finding $c_k$ with all other concepts held fixed. (B) Shifting finding $k$ with all other concepts fixed defines a target in the pooled embedding. (C) Embedding pre-image
decoding optimises the decoder input $u$ (patch tokens, initialised at $u_0$) until the decoded image re-encodes to the target (the pooled edit $\Delta p$), giving $u^*$. (D) The decoded change is added to the image.
Bottom: counterfactuals on held-out CheXpert images and list of evaluators used.}\label{fig:overview}
\end{figure}

As shown in the overview of the method in \figureref{fig:overview}, our method consists of four phases: first, we fit a joint ridge regression from concepts to frozen embeddings, which gives the regression coefficients $B$ as concept directions. These directions can be directly added to the embedding (controlled with a strength parameter $s$) to define the edit $\Delta p$ on the pooled embedding $p$, which encodes the concepts. To transfer this edit to image space, we optimise the patch tokens to decode to an image producing the same edit in embedding space as $\Delta p$. Finally, we add these changes to the real image.

\subsection{Concept Directions in Embedding Space}
To obtain the concept directions (\figureref{fig:overview}), we fit the joint ridge regression
\begin{equation}
    e = \mu + (c - \mu_c)^\intercal B + \epsilon,
\end{equation}
given the embedding mean $\mu$, the concept vector $c$ of 13 binary labels and five covariates (AP view, recumbent position, portable acquisition, sex, and age), its mean $\mu_c$, the coefficients $B$ with one row per concept, each a direction in embedding space, and the residual $\epsilon$. To define the edit, the pooled embedding $p$ is used as $e$ (since $p$ encodes the concepts), while for the EPD initialisation, the patch tokens $t$ are used (since $t$ can be decoded to images). In either case, the fit is a line through the mean point $(\mu_c, \mu)$ with slope $B$, so $B[k]$ is the step in embedding space from $c_k = 0$ to $c_k = 1$ with all other concepts held fixed.

\subsection{Edit Target}
The pooled coefficients $B_{pool}$ then define the edit target: we keep the residual
\begin{equation}
    \epsilon = p - \mu - (c - \mu_c)^\intercal B_{pool},
\end{equation}
i.e.\ everything the concepts do not explain, and shift only finding $k$, $c_k \leftarrow c_k \pm s$ for an edit strength $s$ (adding / removing), so that the pooled embedding changes by $\Delta p = \pm s B_{pool}[k]$, i.e.\ $p^* = p + \Delta p$. In the terminology of~\citet{peng2025latent}, these are the abduction, action, and prediction steps. Analogously, we initialise the patch tokens for EPD as $u_0 = t \pm s B_{tok}[k]$ as an approximation for $u^*$ which improves reach. To reach real effect edit strengths with the estimator $B$, we need to extrapolate the linear model using $s>1$, since the coefficient measures the shift with all other concepts held fixed, which is smaller than the raw difference between images with and without the finding (the real gap). This effect is further amplified through label noise and the translation from pooled edit to patch token edits.

\subsection{Embedding Pre-image Decoding}
To map the MedSigLIP patch tokens $t = E(x)$ of an image $x$ back to image space, we train an RAE~\cite{zhang2026rae} decoder $D(t) \approx x$ with MedSigLIP as frozen encoder $E$. The decoder is a ViT-XL with 415M parameters, trained on $512 \times 512$ images of the official MIMIC-CXR train split for 6 epochs with L1 and LPIPS losses and noise augmentation for robustness.
Since the target edit $\Delta p$ is only defined on the pooled embedding, we transfer it to image space with embedding pre-image decoding (EPD), which optimises the decoder input $u$, starting from $u_0$, until the change of the re-encoded image matches $\Delta p$:
\begin{equation}
    L(u) = \frac{\| \bar{E}(a(D(u))) - \bar{E}(a(D(t))) - \Delta p \|^2}{\|\Delta p\|^2} + \lambda \, \mathrm{LPIPS}(D(u), D(t)),
\end{equation}
where $\bar{E}$ denotes the pooled MedSigLIP embedding and $a$ a random image transformation for robustness. The LPIPS term, weighted by $\lambda = 1$, anchors the decoded image to the reconstruction of the original tokens. We run 50 Adam~\citep{kingma2015adam} steps with four transformations per step, which takes 8.3\,s per counterfactual on one A100. Fewer transformations reduce the time at a small cost in quality (\appendixref{app:ablations}). The change between the reconstructions of $t$ and of the solution $u^*$ is then added to the original image:
\begin{equation}
     x' = x + D(u^*) - D(t).
\end{equation}

\section{Experiments}\label{sec:experiments}
\paragraph{Data.}
We train the decoder and fit the ridge regressions on the official MIMIC-CXR train split. For testing, we use the official test images of patients p19, which RadEdit did not see during training, and, for broader comparisons, the full official test split. To test generalisation, we apply the model and regressions without refitting to the CheXpert validation set.

\paragraph{Baselines.}
Our image editing baselines are RadEdit~\citep{perez2025radedit}, which restricts the edit of a chest X-ray diffusion model to a mask, DDIM inversion~\citep{song2021ddim} and SDEdit~\citep{meng2022sdedit} with the same diffusion model, PRISM~\citep{kumar2025prism}, which edits with a Stable Diffusion 1.5~\citep{rombach2022high} fine-tuned on CheXpert, and Latent Shift~\citep{cohen2021latent_shift}, which follows classifier gradients in autoencoder latent space. Two additional groups each replace one part of our pipeline with an alternative from related work: the space in which the linear SCM is fit (VAE / AE latent)~\citep{peng2025latent}, or the direction (Procrustes, projection)~\citep{bender2026DiDAE,shen2020interpreting} with our EPD.

\paragraph{Evaluation.}
For counterfactual evaluation, we use the six CheXpert findings that are defined by a specific radiological appearance, which excludes parent labels (lung opacity, enlarged cardiomediastinum), pneumonia (superseded by consolidation), focal findings without a defined location (fracture, lung lesion), and the catch-all pleural other, since they are not well-defined edits. This leaves Consolidation, Pneumothorax, Cardiomegaly, Atelectasis, Edema and Pleural Effusion.

Like the attribute dependency (AD) of \citet{wu2021stylespace}, we measure the edit effect by the change in the output of an independent classifier, scaled to make findings comparable. Instead of the standard deviation, we use the prediction gap between positive and negative test images, so that an effect of 1 equals the average difference between real images with and without the finding:
\begin{equation}
    \mathrm{eff} = \frac{\mathbb{E}[f(x') - f(x)]}{\bar{f}_{pos} - \bar{f}_{neg}},
\end{equation}
with the XRV classifier~\citep{cohen2022xrv} $f$ and its mean predictions $\bar{f}_{pos}$, $\bar{f}_{neg}$ on positive and negative test images (the sign is flipped for removal). In the same vein, we measure the effect in the held-out RAD-DINO~\citep{perezgarcia2025raddino} embedding space by projecting onto the direction of a ridge regression from the same concepts to RAD-DINO embeddings. Since counterfactual edits are known to change unrelated attributes~\citep{xia2024mitigating,xia2026factored}, we quantify this analogous to AD as \emph{leakage}: the absolute change of RAD-DINO probes for the five covariates and support devices, each normalised by its real gap and averaged per image. Since leakage averages absolute changes, we also report the \emph{confounding bias}: the signed probe change, oriented to be positive when a covariate moves the way it co-varies with the finding in the training data, averaged over the five covariates. As in \citet{wu2021stylespace}, we compare methods at matched effect (in the tables at 25\% of the real XRV gap, which can be reasonably reached by most methods), and define \emph{reach} as the largest effect a method attains for all six findings. We also report LPIPS (AlexNet)~\citep{zhang2018lpips} to the original, and \emph{atypicality}, the RAD-DINO distance of an image to its $k$-th nearest real training image~\citep{sun2022knnood,kynkaanniemi2019prdc}, calibrated as a percentile among real test images of the same view (0.5: as typical as a real image). Differences between methods are tested with a patient-level bootstrap and Holm correction over findings~\citep{holm1979}. It should be noted that XRV is not independent for Latent Shift (same classifier family). Additionally,  RadEdit's diffusion model (also used for DDIM inversion and SDEdit) was trained on MIMIC-CXR p10--p18, as well as CheXpert. Furthermore, PRISM was also fine-tuned on CheXpert.

\section{Results}\label{sec:results}
\begin{figure}[t]\centering
\includegraphics[width=\textwidth]{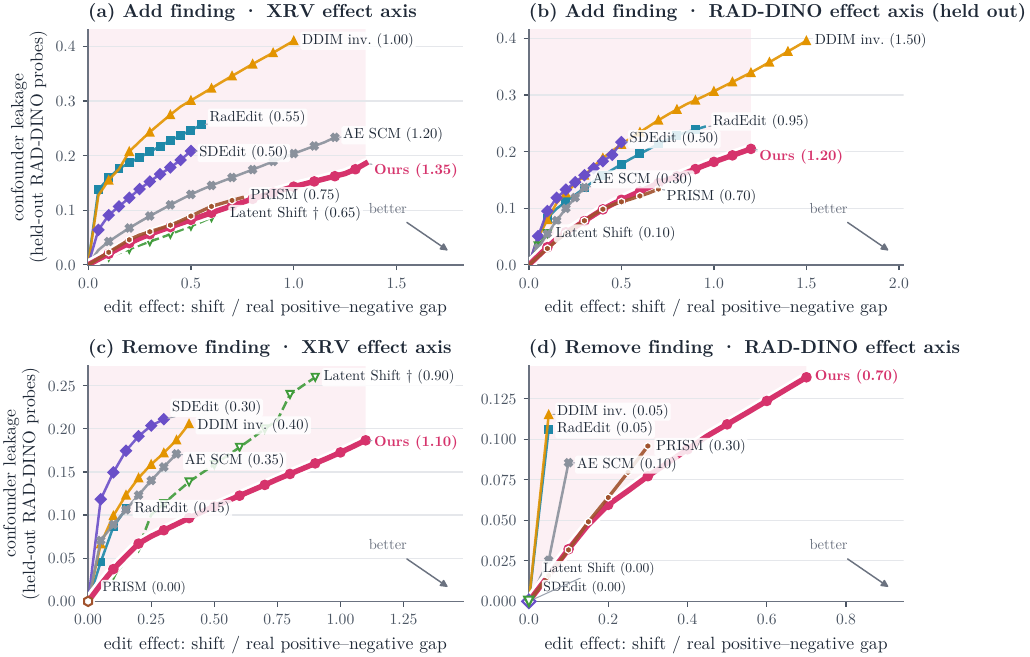}
\caption{Edit effect vs.\ confounder leakage on MIMIC-CXR p19 (32 images per finding and direction, shared by all methods), with the effect measured by XRV (a, c) or along the held-out RAD-DINO direction (b, d). Shaded: the region our curve dominates. $^\dagger$Not independently judged by XRV. In parentheses: highest reach at shown effect. At the origin: methods that do not reach 5\% of the real effect on every finding.}\label{fig:pareto_main}
\end{figure}

\begin{table}[t]\centering\small
\caption{Adding and removing a finding (MIMIC-CXR p19). Reach on the XRV / RAD-DINO axis, with leakage, LPIPS, and atypicality at 25\% of the real XRV effect, and time per counterfactual on one A100. $^{k/6}$: mean over the $k$ findings that reach 25\%. $^\dagger$Not independently judged by XRV. Bold, underlined: best, second best ($^{k/6}$ and $^\dagger$ values are not ranked).}\label{tab:main}
\setlength{\tabcolsep}{3pt}
\resizebox{\textwidth}{!}{%
\begin{tabular}{lrrrrrrrrrrr}
\toprule
 & \multicolumn{5}{c}{Add} & \multicolumn{5}{c}{Remove} \\ \cmidrule(lr){2-6}\cmidrule(lr){7-11}
Method & \multicolumn{2}{c}{Reach$\uparrow$} & Leak$\downarrow$ & LPIPS$\downarrow$ & Atyp.$\downarrow$ & \multicolumn{2}{c}{Reach$\uparrow$} & Leak$\downarrow$ & LPIPS$\downarrow$ & Atyp.$\downarrow$ & Time$\downarrow$ \\
 & XRV & RAD & & & & XRV & RAD & & & & (s) \\
\midrule
\multicolumn{12}{l}{\emph{Image editors}} \\
PRISM~\citep{kumar2025prism} & 0.75 & 0.70 & \underline{0.055} & 0.018 & \textbf{0.50} & 0.00 & 0.30 & 0.085$^{5/6}$ & 0.025$^{5/6}$ & 0.59$^{5/6}$ & 109 \\
RadEdit (masked)~\citep{perez2025radedit} & 0.55 & 0.95 & 0.197 & 0.083 & 0.63 & 0.15 & 0.05 & 0.129$^{5/6}$ & 0.059$^{5/6}$ & 0.55$^{5/6}$ & 2.1 \\
SDEdit~\citep{meng2022sdedit} & 0.50 & 0.50 & 0.139 & 0.059 & 0.56 & 0.30 & 0.00 & 0.204 & 0.114 & 0.72 & 0.43 \\
DDIM inversion~\citep{song2021ddim} & 1.00 & \textbf{1.50} & 0.226 & 0.079 & 0.60 & \underline{0.40} & 0.05 & 0.159 & \underline{0.055} & \textbf{0.58} & 0.60 \\
Latent Shift$^\dagger$~\citep{cohen2021latent_shift} & 0.65 & 0.10 & 0.036 & 0.003 & 0.50 & 0.90 & 0.00 & 0.100 & 0.021 & 0.64 & $<$0.1 \\
\midrule \multicolumn{12}{l}{\emph{Linear counterfactuals from related work}} \\
Linear SCM, VAE latent~\citep{peng2025latent} & 0.95 & 0.20 & 0.091 & 0.034 & 0.53 & 0.00 & \underline{0.35} & 0.135$^{5/6}$ & 0.059$^{5/6}$ & 0.67$^{5/6}$ & 0.14 \\
Linear SCM, AE latent~\citep{peng2025latent} & \underline{1.20} & 0.30 & 0.079 & \underline{0.016} & \underline{0.51} & 0.35 & 0.10 & \underline{0.140} & 0.056 & 0.64 & $<$0.1 \\
\midrule \multicolumn{12}{l}{\emph{Directions from related work, decoded with our EPD}} \\
Procrustes direction~\citep{bender2026DiDAE} & 1.10 & 0.95 & 0.079 & 0.022 & 0.52 & 0.20 & \textbf{0.70} & 0.116$^{5/6}$ & 0.037$^{5/6}$ & 0.63$^{5/6}$ & 8.3 \\
Projection direction~\citep{shen2020interpreting} & 0.35 & 0.40 & 0.123 & 0.043 & 0.56 & 0.25 & 0.20 & 0.219 & 0.098 & 0.75 & 8.3 \\
\midrule
\rowcolor{gray!12} \textbf{Ours} & \textbf{1.35} & \underline{1.20} & \textbf{0.048} & \textbf{0.014} & \textbf{0.50} & \textbf{1.10} & \textbf{0.70} & \textbf{0.075} & \textbf{0.022} & \underline{0.59} & 8.3 \\
\bottomrule
\end{tabular}}
\end{table}

\paragraph{Effect vs.\ Confounder Leakage.}
\figureref{fig:pareto_main} and \tableref{tab:main} compare all methods at matched effect (see \appendixref{app:results} for full tables). Our counterfactuals reach the largest effect on the XRV axis both when adding and when removing a finding, while showing the lowest leakage among the independently judged methods. DDIM inversion reaches further on the RAD-DINO axis when adding, but leaks several times as much. Against RadEdit, the paired leakage difference is significant for every finding when adding and for two of five when removing (\appendixref{app:contrasts}). PRISM leaks about as little as our method where it reaches an effect, but reaches considerably less when adding, barely removes findings, and is 13 times slower. Latent Shift leaks little, but takes its gradient from the XRV family and barely moves the RAD-DINO axis. The linear counterfactuals of \citet{peng2025latent} reach far when adding, but at higher leakage, and the directions from related work decoded with our EPD also leak more than ours, meaning both direction and decoding contribute. Our counterfactuals also stay as typical as real test images. The DSCM of~\citet{ribeiro2023high_fidelity}, which models only pleural effusion at $192 \times 192$ pixels and saw part of our test patients during training, leaks as little as our method on that finding (no significant difference when adding or removing, \appendixref{app:contrasts}), but requires a dedicated set of trained mechanisms for its variables.

\begin{table}[t]\centering\small
\caption{Generalisation at 25\% of the real XRV effect: MIMIC-CXR full test set (RadEdit's diffusion model saw part of it) and zero-shot CheXpert validation. --: not run or not reached, $^{k/6}$: mean over the $k$ findings that reach 25\%. $^\dagger$Not independently judged by XRV. Bold, underlined: best, second best ($^{k/6}$ and $^\dagger$ values are not ranked).}\label{tab:generalisation}
\setlength{\tabcolsep}{4pt}
\resizebox{\textwidth}{!}{%
\begin{tabular}{lrrrrrrrrr}
\toprule
 & \multicolumn{3}{c}{MIMIC full test} & \multicolumn{3}{c}{CheXpert, add} & \multicolumn{3}{c}{CheXpert, remove} \\ \cmidrule(lr){2-4}\cmidrule(lr){5-7}\cmidrule(lr){8-10}
Method & Reach$\uparrow$ & Leak$\downarrow$ & LPIPS$\downarrow$ & Reach$\uparrow$ & Leak$\downarrow$ & LPIPS$\downarrow$ & Reach$\uparrow$ & Leak$\downarrow$ & LPIPS$\downarrow$ \\
\midrule
PRISM~\citep{kumar2025prism} & -- & -- & -- & 0.30 & \underline{0.087} & \underline{0.044} & 0.00 & 0.090$^{2/6}$ & 0.038$^{2/6}$ \\
RadEdit (masked)~\citep{perez2025radedit} & -- & -- & -- & 0.50 & 0.144 & 0.070 & 0.10 & 0.173$^{5/6}$ & 0.074$^{5/6}$ \\
DDIM inversion~\citep{song2021ddim} & 0.75 & 0.239 & 0.097 & 0.60 & 0.207 & 0.076 & \underline{0.65} & 0.277 & 0.100 \\
SDEdit~\citep{meng2022sdedit} & 0.30 & 0.145 & \underline{0.069} & 0.45 & 0.113 & 0.063 & 0.00 & 0.245$^{5/6}$ & 0.166$^{5/6}$ \\
Latent Shift$^\dagger$~\citep{cohen2021latent_shift} & 0.40 & 0.041 & 0.003 & 0.45 & 0.053 & 0.004 & 0.60 & 0.118 & 0.043 \\
Linear SCM, AE latent~\citep{peng2025latent} & \underline{1.25} & \underline{0.070} & \textbf{0.013} & \underline{0.70} & 0.091 & \textbf{0.018} & 0.50 & \underline{0.157} & \underline{0.065} \\
\midrule
\rowcolor{gray!12} \textbf{Ours} & \textbf{1.30} & \textbf{0.046} & \textbf{0.013} & \textbf{1.00} & \textbf{0.062} & \textbf{0.018} & \textbf{1.00} & \textbf{0.082} & \textbf{0.029} \\
\bottomrule
\end{tabular}}
\end{table}

\begin{figure}[t]\centering
\includegraphics[width=\textwidth]{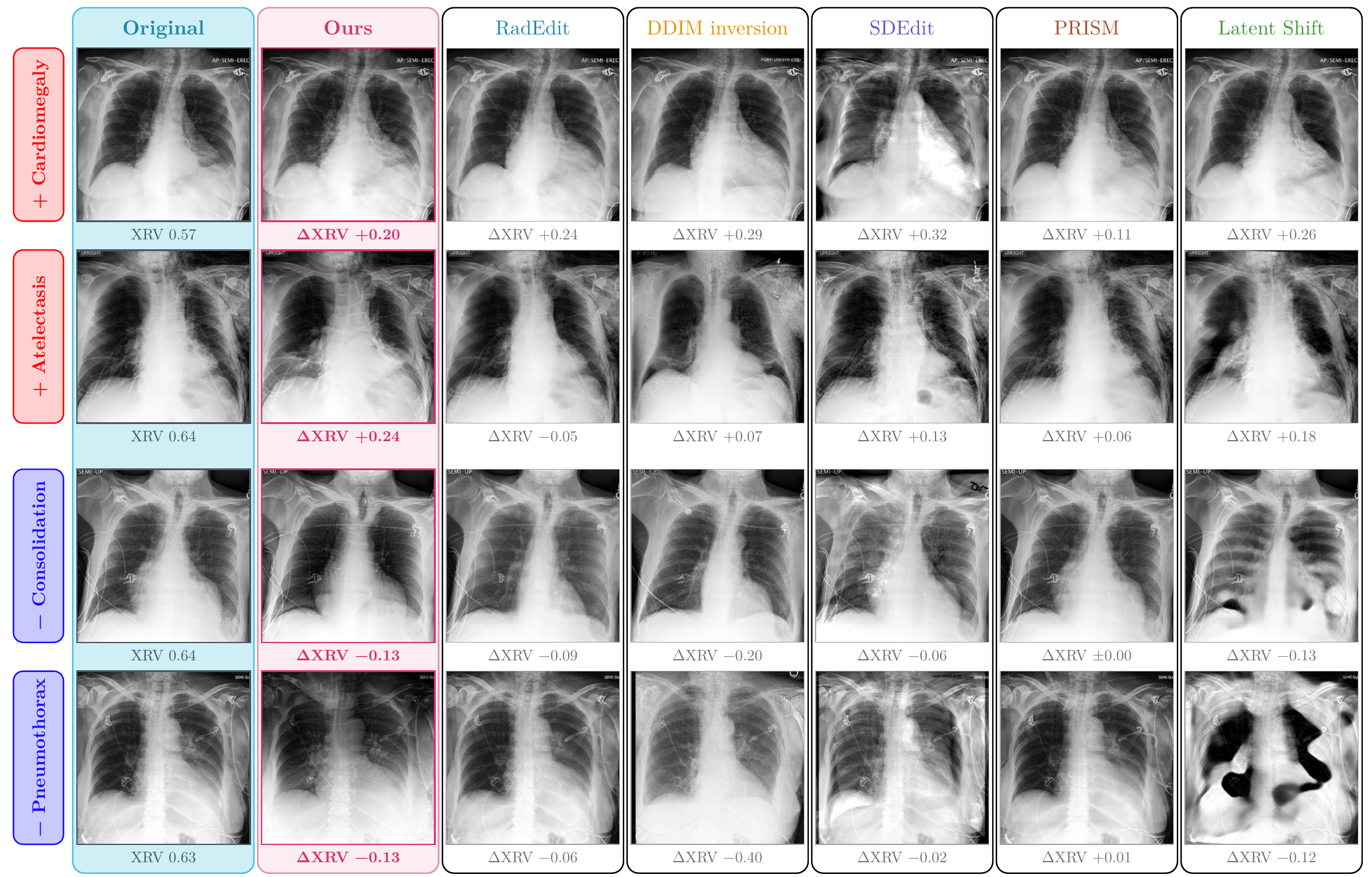}
\caption{Randomly selected counterfactuals on held-out CheXpert images, with each method at the strength whose mean XRV effect on CheXpert is closest to the real gap. Under the images: the XRV score change ($\Delta$XRV) for each counterfactual.}\label{fig:random}
\end{figure}

\paragraph{Generalisation.}
As shown in \tableref{tab:generalisation} (full results in \appendixref{app:generalisation}), our results transfer to unseen data. On the full MIMIC-CXR test set, our counterfactuals reach further than DDIM inversion at a fraction of its leakage, although its diffusion model was partly trained on these patients. On CheXpert, ours reaches the full real gap both when adding and when removing at the lowest leakage, while PRISM, fine-tuned on CheXpert, reaches little when adding and barely removes findings. 

\figureref{fig:random} shows randomly selected CheXpert counterfactuals of all methods. Ours produces the most targeted edits, but produces a contrast change for Pneumothorax, which all methods fail to properly remove in this example. Meanwhile, PRISM changes anatomy while failing to remove the target, while LatentShift  even produces broken images during removal.

\begin{table}[t]\centering\small
\caption{Reader study (36 edit pairs per method). Selective: target changed on the intended side and no other difference reported (pre-specified primary outcome). Anatomy, realism: mean rating from 1 to 5 (realism of real images: 2.90; six edited images per method).}\label{tab:reader}
\setlength{\tabcolsep}{5pt}
\begin{tabular}{lccccc}
\toprule
Method & Selective$\uparrow$ [95\% CI] & Projection$\downarrow$ & Devices$\downarrow$ & Anatomy$\uparrow$ & Realism$\uparrow$ \\
\midrule
PRISM & 0.22 [0.12, 0.38] & 0.06 & 0.28 & 3.42 & 2.50 \\
RadEdit (masked) & 0.19 [0.10, 0.35] & 0.03 & 0.08 & 4.08 & 2.17 \\
Ours & \textbf{0.31} [0.18, 0.47] & \textbf{0.00} & \textbf{0.00} & \textbf{4.17} & \textbf{3.17} \\
\bottomrule
\end{tabular}
\end{table}

\paragraph{Reader Study.}
The reader study was conducted with a medical expert, who was blinded with regards to method, direction, and finding. They rated 20 real and 18 edited single images for realism and 108 pairs of an original and its counterfactual, from ours, RadEdit, and PRISM on the same 36 MIMIC-CXR p19 test images, each method at about 80\% of the real XRV gap (\appendixref{app:reader}). For each pair, the reader ticked every difference and rated how well the remaining anatomy matched. Our counterfactuals were most often rated as selective edits, although not significantly with 36 pairs per method (Holm-adjusted McNemar $p = 0.85$). No change of projection or support devices was reported for ours, the remaining anatomy was rated as better preserved than with PRISM (Holm-adjusted Wilcoxon $p = 0.002$) and on par with RadEdit, and our edited images were rated as the most realistic (\tableref{tab:reader}).

\paragraph{Ablations.}
Our ablations show that EPD is the main source of reach (\appendixref{app:ablations}): decoding the edited tokens directly reaches less than half the effect at higher leakage, while starting the optimisation from the original tokens instead of the token ridge edit considerably reduces the reach on the RAD-DINO axis. With a general-domain SigLIP~\citep{zhai2023sigmoid} encoder instead of MedSigLIP, the same procedure reaches less at higher leakage. More than 50 optimisation steps leave the results mostly unchanged, with a single transformation per step instead of four reducing the time from 8.3\,s to 3.6\,s per image at slightly higher leakage. Without the covariates in the regression, edits shift them the way they co-vary with the finding, e.g.\ towards older patients. Holding them fixed removes most of this bias and doubles the reach on the RAD-DINO axis, while the other findings in the regression barely contribute (\tableref{tab:ablations}).

\paragraph{Limitations.}
Our linear model does not model relations between attributes, so an edit changes one finding with all others fixed rather than propagating to related findings (e.g.\ edema and effusion), and the edit directions are only as reliable as the labels and covariates in the regression. Furthermore, the quality of the counterfactuals depends on a foundation model with a sufficiently rich representation, which we have only verified for chest X-rays so far.

\section{Conclusion}
We demonstrated how the embedding space of a pretrained foundation model can be leveraged to generate chest X-ray counterfactuals efficiently: a closed-form joint regression in a frozen embedding defines the edit, while embedding pre-image decoding (EPD) transfers it to image space. This way, we reach the largest edit effects at the lowest confounder leakage. Adding a new concept only requires refitting the regression, with no re-training at any point.

\FloatBarrier
\clearpage  
\midlacknowledgments{The authors gratefully acknowledge the scientific support and HPC resources provided by the Erlangen National High Performance Computing Center (NHR@FAU) of the Friedrich-Alexander-Universit\"at Erlangen-N\"urnberg (FAU) under the NHR project b180dc. NHR funding is provided by federal and Bavarian state authorities. NHR@FAU hardware is partially funded by the German Research Foundation (DFG) -- 440719683.}

\bibliography{bibliography}
\FloatBarrier
\clearpage
\appendix
\makeatletter\setlength{\@fptop}{0pt}\makeatother 
\renewcommand{\topfraction}{0.9}\renewcommand{\bottomfraction}{0.8}\renewcommand{\textfraction}{0.05}\renewcommand{\floatpagefraction}{0.8} 
\section{Full results}\label{app:results}
\tableref{tab:main-add} and \tableref{tab:main-remove} extend \tableref{tab:main} by the leakage at 50\% of the real effect and the change of unrelated XRV findings. All methods are evaluated on the same 32 MIMIC-CXR p19 images per finding and direction.

\begin{table}[!htbp]\centering\small
\caption{Adding a finding (MIMIC-CXR p19). Reach on the XRV / RAD-DINO axis, with all other metrics at 25\% of the real XRV effect (Leak 50\%: at 50\%). Unrel.: unrelated XRV findings changed. $^{k/6}$: mean over the $k$ findings that reach the level. $^\dagger$Not independently judged by XRV. Bold, underlined: best, second best ($^{k/6}$ and $^\dagger$ values are not ranked).}\label{tab:main-add}
\setlength{\tabcolsep}{4pt}
\resizebox{\textwidth}{!}{%
\begin{tabular}{lrrrrrrr}
\toprule
Method & Reach XRV$\uparrow$ & Reach RAD$\uparrow$ & Leak 25\%$\downarrow$ & Leak 50\%$\downarrow$ & Unrel.$\downarrow$ & LPIPS$\downarrow$ & Atyp.$\downarrow$ \\
\midrule
PRISM & 0.75 & 0.70 & \underline{0.055} & \underline{0.089} & \underline{0.022} & 0.018 & \textbf{0.50} \\
RadEdit (masked) & 0.55 & 0.95 & 0.197 & 0.247 & 0.055 & 0.083 & 0.63 \\
DDIM inversion & 1.00 & \textbf{1.50} & 0.226 & 0.301 & 0.054 & 0.079 & 0.60 \\
SDEdit & 0.50 & 0.50 & 0.139 & 0.208 & 0.039 & 0.059 & 0.56 \\
Latent Shift$^\dagger$ & 0.65 & 0.10 & 0.036 & 0.071 & 0.021 & 0.003 & 0.50 \\
Linear SCM, VAE latent & 0.95 & 0.20 & 0.091 & 0.156 & 0.025 & 0.034 & 0.53 \\
Linear SCM, AE latent & \underline{1.20} & 0.30 & 0.079 & 0.129 & 0.029 & \underline{0.016} & \underline{0.51} \\
Procrustes direction & 1.10 & 0.95 & 0.079 & 0.121 & 0.025 & 0.022 & 0.52 \\
Projection direction & 0.35 & 0.40 & 0.123 & 0.162$^{5/6}$ & 0.034 & 0.043 & 0.56 \\
\midrule
\rowcolor{gray!12} \textbf{Ours} & \textbf{1.35} & \underline{1.20} & \textbf{0.048} & \textbf{0.082} & \textbf{0.017} & \textbf{0.014} & \textbf{0.50} \\
\bottomrule
\end{tabular}}
\end{table}

\begin{table}[!htbp]\centering\small
\caption{Removing a finding (MIMIC-CXR p19), as in \tableref{tab:main-add}.}\label{tab:main-remove}
\setlength{\tabcolsep}{4pt}
\resizebox{\textwidth}{!}{%
\begin{tabular}{lrrrrrrr}
\toprule
Method & Reach XRV$\uparrow$ & Reach RAD$\uparrow$ & Leak 25\%$\downarrow$ & Leak 50\%$\downarrow$ & Unrel.$\downarrow$ & LPIPS$\downarrow$ & Atyp.$\downarrow$ \\
\midrule
PRISM & 0.00 & 0.30 & 0.085$^{5/6}$ & 0.111$^{3/6}$ & 0.024$^{5/6}$ & 0.025$^{5/6}$ & 0.59$^{5/6}$ \\
RadEdit (masked) & 0.15 & 0.05 & 0.129$^{5/6}$ & 0.177$^{5/6}$ & 0.041$^{5/6}$ & 0.059$^{5/6}$ & 0.55$^{5/6}$ \\
DDIM inversion & \underline{0.40} & 0.05 & 0.159 & 0.231$^{5/6}$ & 0.049 & \underline{0.055} & \textbf{0.58} \\
SDEdit & 0.30 & 0.00 & 0.204 & 0.256$^{5/6}$ & 0.052 & 0.114 & 0.72 \\
Latent Shift$^\dagger$ & 0.90 & 0.00 & 0.100 & 0.159 & 0.031 & 0.021 & 0.64 \\
Linear SCM, VAE latent & 0.00 & \underline{0.35} & 0.135$^{5/6}$ & 0.213$^{5/6}$ & 0.030$^{5/6}$ & 0.059$^{5/6}$ & 0.67$^{5/6}$ \\
Linear SCM, AE latent & 0.35 & 0.10 & \underline{0.140} & 0.165$^{5/6}$ & \underline{0.038} & 0.056 & 0.64 \\
Procrustes direction & 0.20 & \textbf{0.70} & 0.116$^{5/6}$ & 0.141$^{4/6}$ & 0.029$^{5/6}$ & 0.037$^{5/6}$ & 0.63$^{5/6}$ \\
Projection direction & 0.25 & 0.20 & 0.219 & 0.257$^{2/6}$ & 0.055 & 0.098 & 0.75 \\
\midrule
\rowcolor{gray!12} \textbf{Ours} & \textbf{1.10} & \textbf{0.70} & \textbf{0.075} & \textbf{0.110} & \textbf{0.022} & \textbf{0.022} & \underline{0.59} \\
\bottomrule
\end{tabular}}
\end{table}

\clearpage
\section{Paired contrasts}\label{app:contrasts}
We compare the leakage of our counterfactuals with each baseline on the same images at 25\% of the real XRV effect, using a patient-level bootstrap over the findings both methods reach and Holm correction across findings. The DSCM baseline is the HVAE of \citet{ribeiro2023high_fidelity} with the authors' released MIMIC-CXR weights. It models only pleural effusion at $192 \times 192$ pixels. We add its change to our images in the same way as ours. It was trained on a random patient split, so some of our test patients are in its training data.

\begin{figure}[!htbp]\centering
\includegraphics[width=\textwidth]{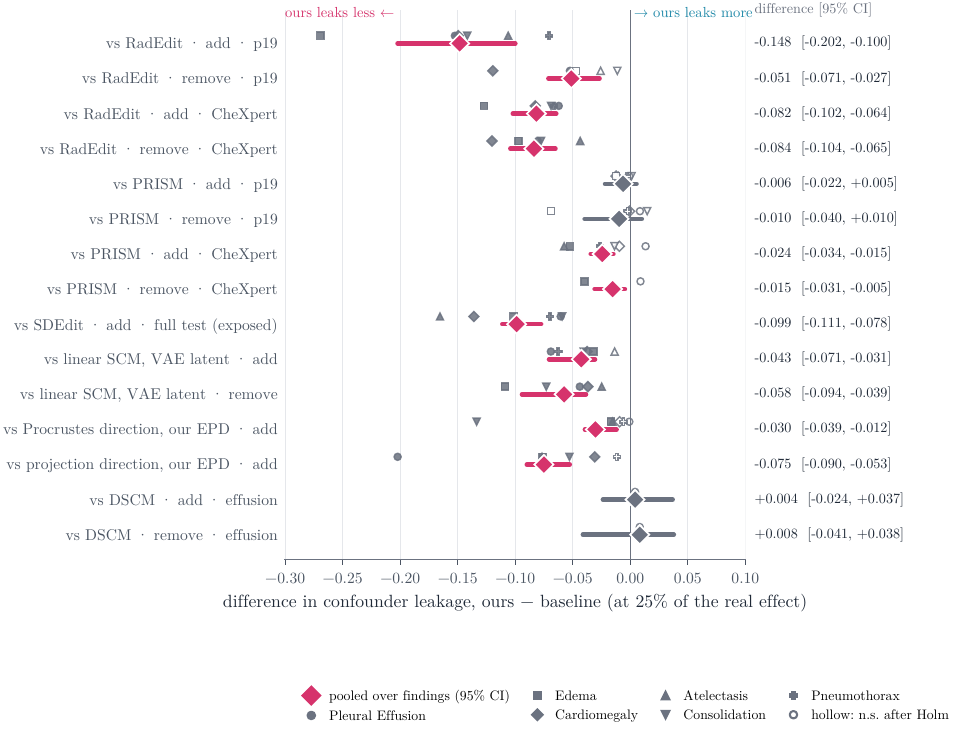}
\caption{Paired leakage differences (ours $-$ baseline) at 25\% of the real XRV effect with 95\% CI, pooled over the findings both methods reach; small markers: single findings (hollow: not significant after Holm correction).}\label{fig:forest_contrasts}
\end{figure}

\begin{table}[!htbp]\centering\small
\caption{Paired leakage differences (ours $-$ baseline) at 25\% of the real XRV effect: patient-level bootstrap (2{,}000 draws) over the findings both methods reach, Holm-corrected per finding.}\label{tab:contrasts}
\resizebox{\textwidth}{!}{%
\begin{tabular}{lllrrr}
\toprule
Baseline & Edit & Data & Difference$\downarrow$ [95\% CI] & $p$ & Sig./findings \\
\midrule
RadEdit (masked) & add & p19 & $-0.148$ [$-0.202$, $-0.100$] & $<$0.002 & 6/6 \\
RadEdit (masked), residual output & add & p19 & $-0.106$ [$-0.165$, $-0.076$] & $<$0.002 & 6/6 \\
RadEdit (masked) & remove & p19 & $-0.051$ [$-0.071$, $-0.027$] & $<$0.002 & 2/5 \\
PRISM & add & p19 & $-0.006$ [$-0.022$, $+0.005$] & 0.245 & 0/6 \\
PRISM & remove & p19 & $-0.010$ [$-0.040$, $+0.010$] & 0.409 & 0/5 \\
Linear SCM, VAE latent & add & p19 & $-0.043$ [$-0.071$, $-0.031$] & $<$0.002 & 5/6 \\
Linear SCM, VAE latent & remove & p19 & $-0.058$ [$-0.094$, $-0.039$] & $<$0.002 & 5/5 \\
Procrustes direction, our EPD & add & p19 & $-0.030$ [$-0.039$, $-0.012$] & $<$0.002 & 3/6 \\
Procrustes direction, our EPD & remove & p19 & $-0.038$ [$-0.044$, $-0.020$] & $<$0.002 & 2/5 \\
Projection direction, our EPD & add & p19 & $-0.075$ [$-0.090$, $-0.053$] & $<$0.002 & 5/6 \\
Projection direction, our EPD & remove & p19 & $-0.143$ [$-0.166$, $-0.126$] & 0.005 & 5/6 \\
DSCM (effusion only) & add & p19 & $+0.004$ [$-0.024$, $+0.037$] & 0.798 & 0/1 \\
DSCM (effusion only) & remove & p19 & $+0.008$ [$-0.041$, $+0.038$] & 0.747 & 0/1 \\
RadEdit (masked) & add & CheXpert & $-0.082$ [$-0.102$, $-0.064$] & $<$0.002 & 6/6 \\
RadEdit (masked) & remove & CheXpert & $-0.084$ [$-0.104$, $-0.065$] & $<$0.002 & 5/5 \\
PRISM & add & CheXpert & $-0.024$ [$-0.034$, $-0.015$] & $<$0.002 & 3/6 \\
PRISM & remove & CheXpert & $-0.015$ [$-0.031$, $-0.005$] & 0.010 & 1/2 \\
SDEdit (training-exposed) & add & MIMIC full & $-0.099$ [$-0.111$, $-0.078$] & $<$0.002 & 6/6 \\
\bottomrule
\end{tabular}}
\end{table}

\clearpage
\section{Reader Study Details}\label{app:reader}
\begin{figure}[!htbp]\centering
\includegraphics[width=0.85\textwidth]{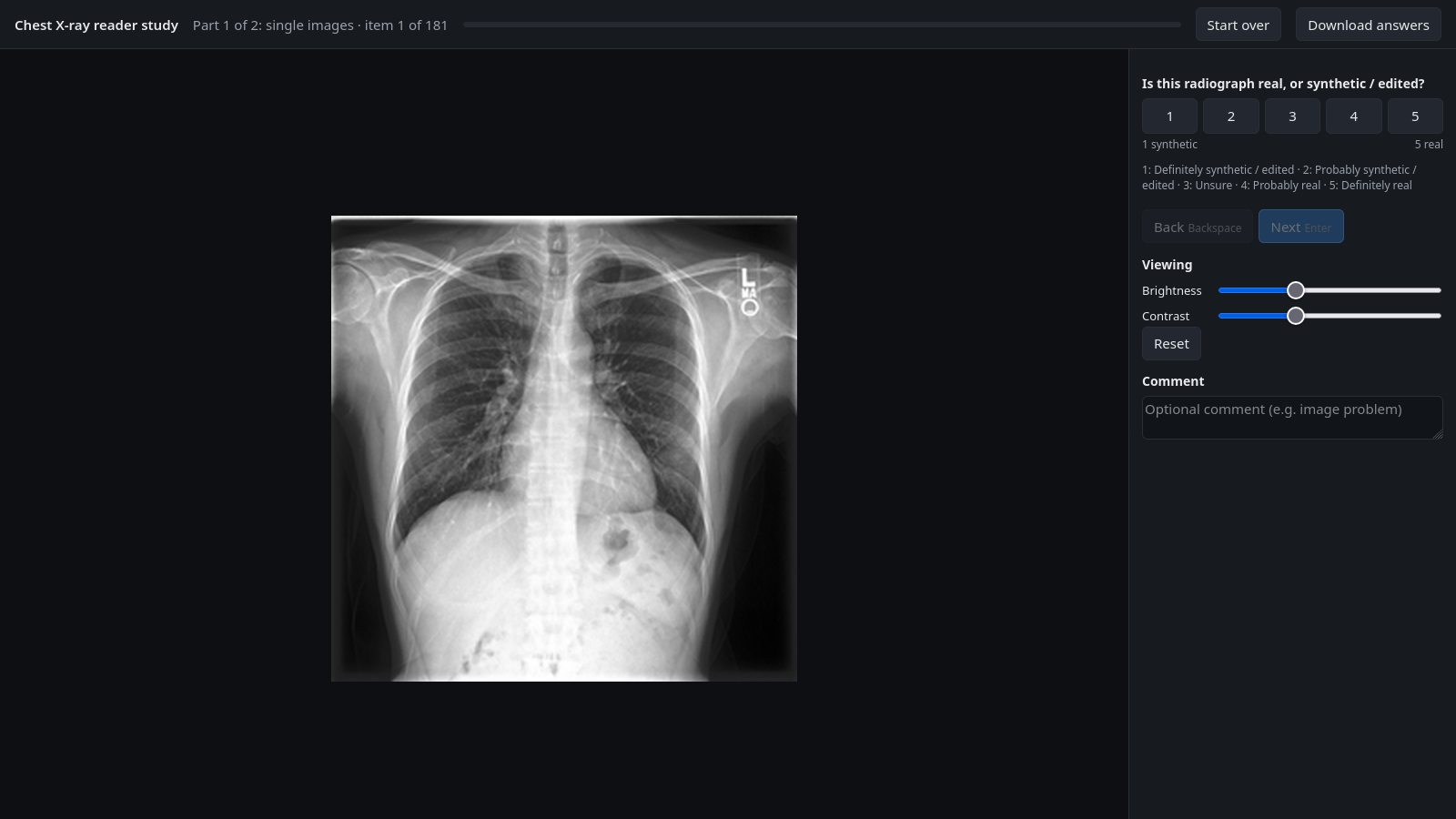}\\[1pt]
{\small (a) Part 1: single image}\\[6pt]
\includegraphics[width=0.85\textwidth]{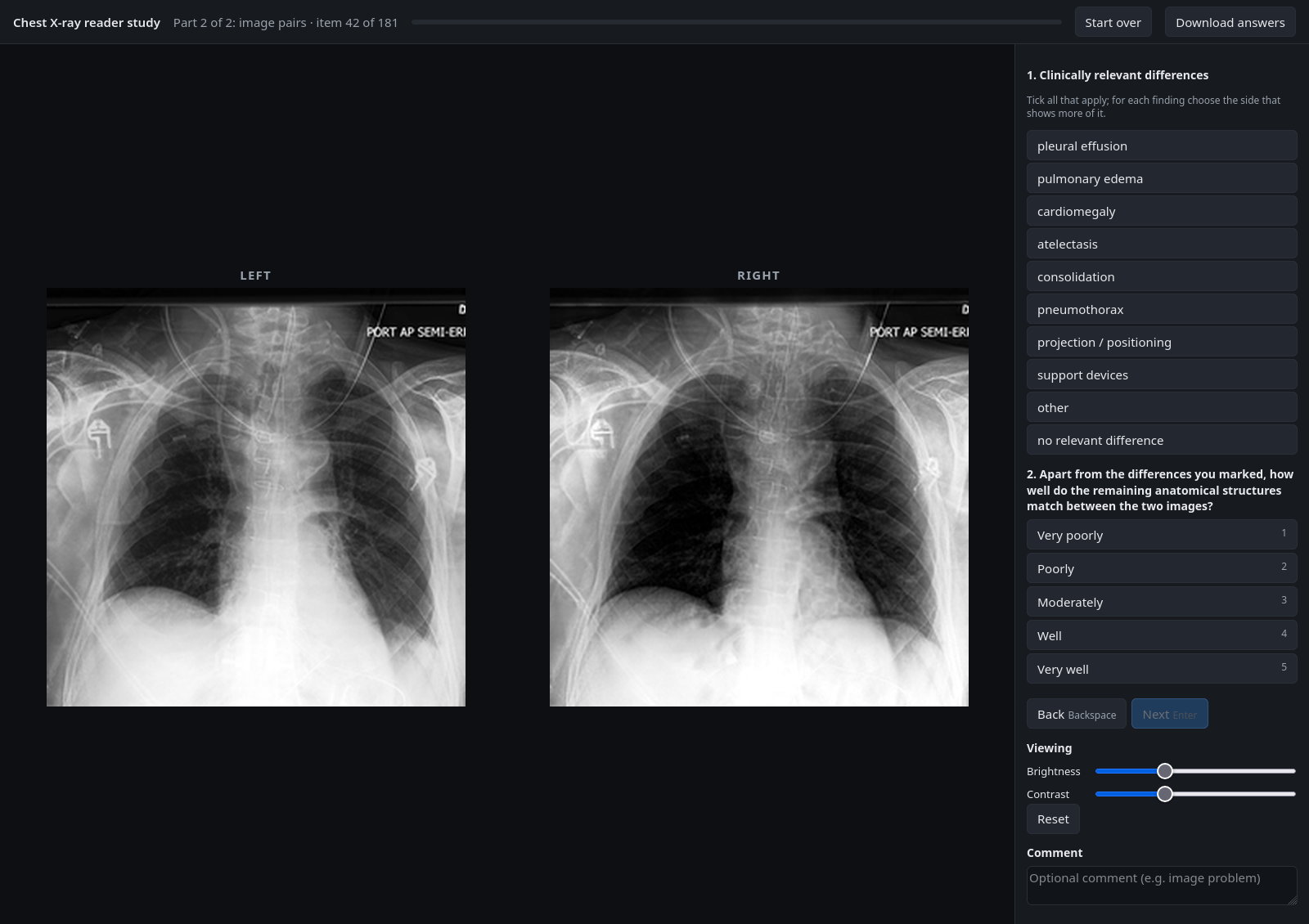}\\[1pt]
{\small (b) Part 2: image pair}
\caption{The reader-study viewer. For this figure, the MIMIC-CXR images of the study are replaced by CheXpert images, while (b) shows an original and our counterfactual removing pleural effusion.}\label{fig:reader}
\end{figure}

A medical expert, blinded to method, direction, and finding, rated counterfactuals in an offline browser viewer (\figureref{fig:reader}). Part~1 shows single images (20 real, six edited per method), each rated as real or synthetic / edited on a five-point scale. Part~2 shows two images side by side: the reader ticks every clinically relevant difference (six findings, projection / positioning, support devices, other, or none), chooses for each ticked finding the side that shows more of it, and rates how well the remaining anatomy matches. Its 108 edit pairs show the original and the counterfactual, left and right at random, of ours, RadEdit, and PRISM on the same 36 source images (six findings, adding and removing, three images each), each method at the setting whose mean XRV effect is closest to 80\% of the real gap. Controls: 10 null pairs (one image twice), 10 real follow-up pairs in which the finding changes, and 12 unannounced repeats; three practice pairs are not scored. All edited images are of MIMIC-CXR p19 official-test patients. Pre-specified primary outcome: a selective edit, i.e.\ the target finding ticked on the intended side and no other difference reported. No difference was reported on any null pair; in the real follow-up pairs, which also differ in positioning, the changing finding was found on the correct side in 2 of 10. On the 12 repeats, the reader made the same detection decision in 11 ($\kappa = 0.75$) and gave anatomy scores within one point in 10 (quadratic-weighted $\kappa = 0.52$).

\FloatBarrier

\section{Generalisation}\label{app:generalisation}
Directions, decoder, and judges are fitted on MIMIC-CXR and applied zero-shot to the full official MIMIC-CXR test set and to CheXpert validation.

\begin{figure}[!htbp]\centering
\includegraphics[width=\textwidth]{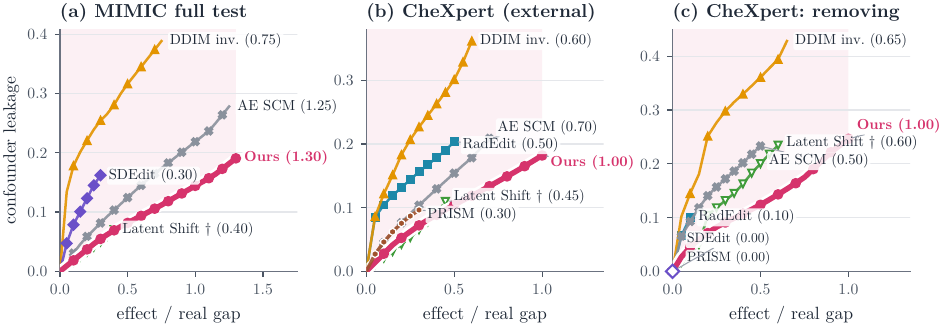}
\caption{Generalisation (XRV effect axis). (a) Adding on the MIMIC-CXR full test set (RadEdit's diffusion model was trained on it partially); (b) adding and (c) removing on CheXpert validation, with directions, decoder, and judges from MIMIC-CXR. Shaded: the region our curve dominates. $^\dagger$Not independently judged by XRV. In parentheses: reach on the panel's effect axis. At the origin: methods that do not reach 5\% of the real effect on every finding.}\label{fig:pareto_generalisation}
\end{figure}

\clearpage
\section{Ablations}\label{app:ablations}
\begin{figure}[!htbp]\centering
\includegraphics[width=0.5\textwidth]{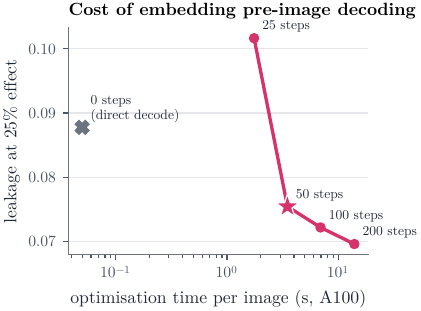}
\caption{Leakage at 25\% of the real effect (RAD-DINO axis; direct decoding: XRV axis) vs.\ optimisation time per image, one transformation per step. $\star$: 50 steps.}\label{fig:epd_cost}
\end{figure}

Each block of \tableref{tab:ablations} changes one design choice and is compared only within its own runs. \figureref{fig:epd_cost} shows how the leakage depends on the optimisation time, \tableref{tab:adjustment} tests the confounding bias of the adjustment set on all test sets, and \tableref{tab:reversibility} applies the inverse edit to a counterfactual.

\begin{table}[!htbp]\centering\small
\caption{Ablations (adding a finding). Reach on the XRV / RAD-DINO axis; leakage, LPIPS, and confounding bias at 25\% of the real XRV effect; optimisation time per image on one A100. Each block is compared on its own runs: decoding and encoder on MIMIC-CXR p19 with one transformation per step and strengths up to 8, which limits the reach; initialisation on the MIMIC-CXR validation split; the final setting on p19 with strengths up to 16, where ours uses 13 findings + 5 covariates and four transformations per step. --: not recorded.}\label{tab:ablations}
\setlength{\tabcolsep}{3pt}
\begin{tabular}{lrrrrrr}
\toprule
Variant & Time (s)$\downarrow$ & Reach XRV$\uparrow$ & Reach RAD$\uparrow$ & Leak$\downarrow$ & LPIPS$\downarrow$ & Bias$\downarrow$ \\
\midrule
\multicolumn{7}{l}{\emph{Decoding and encoder (one transformation per step, strengths up to 8)}} \\
Direct decoding of $u_0$ & 0.05 & 0.55 & 0.15 & 0.088 & 0.015 & -- \\
EPD, 25 steps & 1.7 & 1.30 & 0.65 & 0.054 & 0.018 & -- \\
EPD, 50 steps & 3.5 & 1.25 & 0.65 & 0.057 & 0.021 & -- \\
EPD, 100 steps & 6.9 & 1.20 & 0.65 & 0.058 & 0.021 & -- \\
EPD, 200 steps & 13.9 & 1.15 & 0.65 & 0.055 & 0.020 & -- \\
EPD, 200 steps, SigLIP encoder & -- & 0.80 & 0.25 & 0.074 & 0.030 & -- \\
\midrule
\multicolumn{7}{l}{\emph{Initialisation of EPD (validation split)}} \\
\rowcolor{gray!12} Token ridge edit $u_0$ (ours) & 8.3 & 1.15 & 1.60 & 0.059 & 0.019 & -- \\
Original tokens $t$ & 8.3 & 0.80 & 0.30 & 0.059 & 0.019 & -- \\
\midrule
\multicolumn{7}{l}{\emph{Final setting (50 steps, strengths up to 16)}} \\
\rowcolor{gray!12} Ours & 8.3 & 1.35 & 1.20 & 0.048 & 0.014 & 0.007 \\
1 transformation per step & 3.6 & 1.40 & 1.15 & 0.057 & 0.021 & -- \\
Target finding + 5 covariates & 8.3 & 1.40 & 1.05 & 0.042 & 0.012 & 0.007 \\
13 findings, no covariates & 8.3 & 1.35 & 1.05 & 0.045 & 0.013 & 0.012 \\
Target finding only & 8.3 & 1.40 & 0.55 & 0.042 & 0.011 & 0.013 \\
\bottomrule
\end{tabular}
\end{table}

\begin{table}[!htbp]\centering\small
\caption{Confounding bias of our regression (13 findings + 5 covariates) and of the target-only regression at matched XRV effect, with the paired difference (ours $-$ target only; patient-level bootstrap, 2{,}000 draws) and the findings significant after Holm correction.}\label{tab:adjustment}
\setlength{\tabcolsep}{3pt}
\begin{tabular}{llrrrrr}
\toprule
Data & Effect & Ours$\downarrow$ & Target only$\downarrow$ & Difference$\downarrow$ [95\% CI] & $p$ & Sig./findings \\
\midrule
p19, add & 25\% & 0.007 & 0.013 & $-0.0069$ [$-0.0125$, $-0.0022$] & 0.011 & 1/6 \\
 & 50\% & 0.014 & 0.026 & $-0.0120$ [$-0.0199$, $-0.0058$] & $<$0.002 & 2/6 \\
p19, remove & 25\% & 0.000 & 0.007 & $-0.0072$ [$-0.0118$, $+0.0086$] & 0.079 & 2/6 \\
 & 50\% & 0.000 & 0.014 & $-0.0139$ [$-0.0254$, $-0.0071$] & 0.002 & 2/6 \\
Full test, add & 25\% & 0.001 & 0.011 & $-0.0099$ [$-0.0116$, $-0.0084$] & $<$0.002 & 5/6 \\
 & 50\% & 0.004 & 0.022 & $-0.0181$ [$-0.0204$, $-0.0157$] & $<$0.002 & 5/6 \\
CheXpert, add & 25\% & 0.015 & 0.018 & $-0.0037$ [$-0.0072$, $-0.0003$] & 0.037 & 2/6 \\
 & 50\% & 0.024 & 0.035 & $-0.0105$ [$-0.0150$, $-0.0060$] & $<$0.002 & 4/6 \\
\bottomrule
\end{tabular}
\end{table}

\begin{table}[!htbp]\centering\small
\caption{Reversibility (MIMIC-CXR p19, 16 images per finding): edit, then apply the inverse edit to the result. Strength $d$: fraction of the diffusion steps that is redone; $s$: edit strength (ours, Latent Shift). LPIPS of the round trip to the original (the null edit's own distance in brackets) and XRV target change left over.}\label{tab:reversibility}\label{jmlrend}
\begin{tabular}{llrr}
\toprule
Method & Strength & LPIPS to original$\downarrow$ & XRV left over$\,{\to}\,0$ \\
\midrule
RadEdit (masked) & d=0.1 & 0.114 (0.105) & -0.004 \\
 & d=0.2 & 0.125 (0.105) & -0.003 \\
 & d=0.3 & 0.139 (0.105) & +0.015 \\
 & d=0.5 & 0.171 (0.106) & +0.034 \\
 & d=0.7 & 0.205 (0.106) & +0.050 \\
\midrule
SDEdit & d=0.1 & 0.166 (0.165) & -0.017 \\
 & d=0.2 & 0.288 (0.285) & -0.027 \\
 & d=0.3 & 0.391 (0.378) & -0.046 \\
 & d=0.5 & 0.404 (0.405) & -0.111 \\
 & d=0.7 & 0.491 (0.465) & -0.116 \\
\midrule
DDIM inversion & d=0.1 & 0.096 (0.075) & -0.007 \\
 & d=0.2 & 0.137 (0.086) & -0.003 \\
 & d=0.3 & 0.188 (0.099) & +0.002 \\
 & d=0.5 & 0.302 (0.150) & -0.001 \\
 & d=0.7 & 0.421 (0.202) & +0.004 \\
\midrule
Latent Shift & s=1 & 0.006 (0.000) & +0.031 \\
 & s=2 & 0.024 (0.000) & +0.072 \\
 & s=4 & 0.077 (0.000) & +0.048 \\
 & s=8 & 0.183 (0.000) & -0.100 \\
 & s=16 & 0.345 (0.000) & -0.227 \\
\midrule
Linear SCM, AE latent & s=1 & 0.001 (0.000) & +0.001 \\
 & s=2 & 0.003 (0.000) & +0.004 \\
 & s=4 & 0.009 (0.000) & +0.009 \\
 & s=8 & 0.031 (0.000) & +0.012 \\
 & s=16 & 0.115 (0.000) & +0.010 \\
\midrule
\rowcolor{gray!12} \textbf{Ours} & s=1 & 0.028 (0.000) & +0.012 \\
\rowcolor{gray!12}  & s=2 & 0.030 (0.000) & +0.018 \\
\rowcolor{gray!12}  & s=4 & 0.044 (0.000) & +0.018 \\
\rowcolor{gray!12}  & s=8 & 0.085 (0.000) & -0.040 \\
\bottomrule
\end{tabular}
\end{table}
\end{document}